\pdfoutput=1
\documentclass[conference]{IEEEtran}
\usepackage{times}
\usepackage{amsmath,amssymb}
\usepackage{graphicx}
\usepackage{booktabs}
\usepackage[numbers,sort&compress]{natbib}
\usepackage{multicol}
\usepackage{color}
\definecolor{linkblue}{rgb}{0.06, 0.27, 0.56}
\definecolor{urlblue}{rgb}{0.00, 0.35, 0.72}
\usepackage[bookmarks=true,colorlinks=true,linkcolor=linkblue,citecolor=linkblue,urlcolor=urlblue]{hyperref}
\usepackage[all]{hypcap}

\begin{document}

\title{\vspace{-0.9em}Dynamics-Supervised Continuous Action Learning\vspace{-0.3em}}

\author{%
\IEEEauthorblockN{%
Qishen Wang$^{1,2}$,
Jisong Cai$^{3,2}$,
Yitian Liu$^{3}$,
Zanxin Chen$^{3,2}$,
Hengtao Li$^{4}$,\\
Pengxiang Ding$^{5}$,
Dahua Lin$^{6}$,
Weinan Zhang$^{3,2}$,
Feng Zhao$^{1,\dagger}$,
Yao Mu$^{3,2,\dagger,\ddagger}$%
}\\[0.15em]
\IEEEauthorblockA{\small%
$^{1}$University of Science and Technology of China \quad
$^{2}$Shanghai AI Laboratory \quad
$^{3}$Shanghai Jiao Tong University\\
$^{4}$The Hong Kong University of Science and Technology (Guangzhou) \quad
$^{5}$Zhejiang University \quad
$^{6}$The Chinese University of Hong Kong\\[0.15em]
$^{\dagger}$Corresponding authors \quad $^{\ddagger}$Project leader\\[0.2em]
Code: \url{https://github.com/Wang-qishen/DSAL}%
}%
}

\makeatletter
\let\@IEEEoldmaketitle\@maketitle
\long\def\@maketitle{\@IEEEoldmaketitle
\vspace{-1.2em}
\refstepcounter{figure}\label{fig:teaser}%
\begin{center}\includegraphics[width=\textwidth]{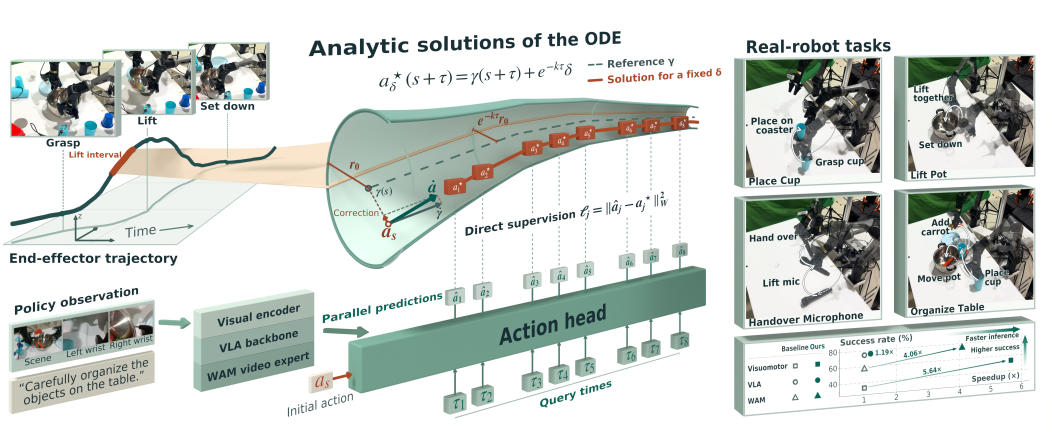}\end{center}
\vspace{-0.45em}
{\footnotesize\textbf{Fig.~\thefigure.} Overview of Dynamics-Supervised Continuous Action Learning (DSAL). Top left: a robot manipulation demonstration and its continuous end-effector trajectory. Top center: supervision-level continuous dynamical modeling and direct supervision targets derived from the closed-form analytic solution of an ordinary differential equation. Bottom left: parallel action-chunk generation framework adapting to visuomotor policies, VLAs, and WAMs. Right: four real-robot manipulation tasks alongside mean task success rate versus inference speedup across three policy architectures on the real robot, where open markers denote baselines and filled markers denote DSAL.\par}
\vspace{-0.35em}}
\makeatother

\maketitle
\setcounter{figure}{1}

\begin{abstract}
Robot imitation learning typically supervises discrete action samples, whereas physical execution is a continuous dynamical process. This raises a fundamental question: should policies learn continuous action dynamics instead, and at which level should continuity enter action learning? Existing continuous action learning introduces continuity at either the representation level, restricting expressiveness to preset function families, or the generation level, where sequential numerical integration incurs latency and error accumulation. We propose Dynamics-Supervised Continuous Action Learning (DSAL), positing continuous dynamical evolution as a more fundamental learning object than discrete samples and placing continuity at the supervision level for the first time. Modeling action evolution with an ordinary differential equation, DSAL uses its closed-form analytic solution as integration-error-free supervision at arbitrary query times. This removes basis constraints and sequential integration, enabling general policies to learn the solution map and generate action chunks in parallel via a batched forward pass. Across visuomotor, vision-language-action, and world action models in simulation, DSAL achieves the highest standard success rate, improves mean success rate under distribution shift by up to 19.00 percentage points, cuts training cost by 48.6\%, accelerates action-head inference by 8.93$\times$--12.56$\times$, and leads in convergence, data and parameter efficiency, and smoothness. Extensive real-robot experiments further confirm joint gains in success rate, speed, and trajectory quality; ablations validate our design, and mechanistic analyses confirm that DSAL enables policies to learn continuous dynamics.
\end{abstract}

\IEEEpeerreviewmaketitle

\section{Introduction}
\label{sec:intro}

Robot imitation learning typically supervises actions at discrete instants of expert demonstrations, learning a mapping from current observations to future action sequences~\cite{mandlekar2022what,shafiullah2022behavior}. This paradigm runs through visuomotor policies~\cite{zhao2023act,chi2023diffusionpolicy,ze2024diffusionpolicy3d}, vision-language-action (VLA) models~\cite{brohan2023rt2,kim2025openvla,black2025pi0,black2025pi05}, and world action models (WAMs)~\cite{du2023unipi,yuan2026fastwam,zhang2026imagewam}, encompassing representative methods ranging from compact visuomotor networks to large-scale multimodal pretrained policies~\cite{brohan2023rt1,openx2024embodiment,ghosh2024octo,liu2025rdt}. Despite substantial differences in model scale, backbone architecture, and action generation mechanism, their action learning rests on the same foundation: a set of expert action values sampled at discrete time points.

Discrete samples, however, do not capture the entirety of an action. Physical robot execution is a dynamical process evolving continuously over time, of which discrete actions are merely cross-sections taken at finitely many instants. When supervision signals consist solely of these discrete cross-sections, a policy can reduce training loss simply by reproducing action values at the sampled instants, without being explicitly required to understand how actions evolve continuously in physical time. Even when prior work improves execution transitions across adjacent action chunks through inference-time prefix constraints~\cite{black2025rtc} or training-time prefix conditioning~\cite{black2025trainingtimertc}, it still confines the policy to the paradigm of fitting discrete-time action samples without altering the object of learning itself.

Motivated by this status quo, we pose two progressive core scientific questions: \textit{First, is the continuous dynamical evolution of actions in physical time a more fundamental and effective object of learning than discrete action samples? Second, if continuous action dynamics serves as the object of learning, at which level of action learning should the inductive bias of continuous-time structure be placed?}

We categorize existing efforts that introduce continuous-time structure into action learning along two inductive-bias pathways: the representation-level pathway and the generation-level pathway. Representation-level methods encode continuity into the output parameterization of actions---for instance, parameterizing trajectories via splines~\cite{tian2026splinepolicy}, B-spline control points~\cite{han2026bsplinepolicy}, or neural implicit fields~\cite{sitzmann2020siren,liu2026niaf}, or combining B-splines with flow matching~\cite{yang2026abpolicy}; such methods trade degrees of freedom in expression for trajectory smoothness, confining output capability to the shapes permitted by a prescribed function family. Generation-level methods instead encode continuity into the inference generation process, fitting a local velocity field in action space and numerically integrating it step by step along physical time~\cite{jiang2025streamingflow,jia2026odepolicy,wang2026odeaction}; this recursive mechanism achieves continuity at the cost of sacrificing parallelism and accumulating errors across integration steps.

\looseness=-1 To resolve this dilemma, we propose---to the best of our knowledge for the first time---a new paradigm that places continuous-time inductive bias at the supervision level (Fig.~\ref{fig:teaser}). We describe the continuous dynamical evolution of actions in physical time with an ordinary differential equation and leverage its closed-form analytic solution to construct training supervision targets at arbitrary query times. Because the analytic solution expresses the action at any future instant directly as a function of the initial action and the elapsed time interval, target construction neither traverses intermediate instants nor carries numerical integration error. The dynamical structure of continuous evolution is thereby translated directly into supervision signals in the training data: an off-the-shelf action prediction network need only learn this continuous-time solution map. Consequently, we simultaneously eliminate the function-family constraints of the representation level and the sequential integration cost of the generation level, outputting the entire future action chunk in parallel via a batched forward pass.

Building on this design, we formulate our central scientific hypothesis: if a policy takes the continuous dynamical evolution of actions as its true object of learning, with continuity carried by the supervision level rather than constrained representations or sequential integration, it should exhibit verifiable advantages across three dimensions---training, generalization, and computation. On the training side, because all query times share a unified continuous dynamical constraint, the network should converge faster with fewer demonstration samples and smaller model capacity. On the generalization side, supervision targets constructed uniformly from continuous dynamics compel the network to capture the underlying dynamical law governing actions rather than memorize isolated sample points, thereby sustaining high in-distribution accuracy while achieving stronger generalization under environmental and distribution shifts. On the computational side, because continuity is borne entirely by the supervision targets and inference requires no step-by-step recursive integration along physical time, these capability gains incur no latency penalty and instead reduce both training and inference costs.

\looseness=-1 Through extensive simulation and real-robot experiments, we systematically test and corroborate this hypothesis across three policy architectures: visuomotor policies, VLA models, and WAMs. In visuomotor policy evaluations, DSAL achieves the highest success rate on standard LIBERO~\cite{liu2023libero} and surpasses the explicit ODE baseline~\cite{jia2026odepolicy} by 19.00 percentage points on LIBERO-Plus~\cite{fei2026liberoplus} under distribution shift. It cuts training compute cost by 48.6\% relative to the explicit ODE baseline and remains robust under constrained data and model capacity---maintaining a 13.13 percentage-point lead over explicit ODE with only 5 demonstrations per task and sustaining a 93.04\% success rate when the action module is compressed to 1.5M parameters---while accelerating action-head and full-policy inference by 12.56$\times$ and 3.68$\times$ over explicit ODE, respectively, and yielding the smoothest executed trajectories. On large-scale pretrained architectures~\cite{black2025pi05,zhang2026imagewam}, DSAL likewise accelerates action-head inference by approximately 9$\times$ relative to their respective baselines while consistently outperforming them under distribution shift. On a real-robot platform, we comprehensively validate this paradigm on representative manipulation tasks across all three architectures: task success rate and motion smoothness improve in tandem, with mean task success rates increasing by 20.00 and 17.50 percentage points for the visuomotor policy and WAM, respectively, and inference accelerating by up to 5.64$\times$. Finally, ablation studies and mechanistic analyses confirm the effectiveness of our dynamics-supervised design and verify that the network accurately learns the continuous dynamical law characterized by the analytic solution.

\begin{figure*}[!t]
\centering
\includegraphics[width=\textwidth]{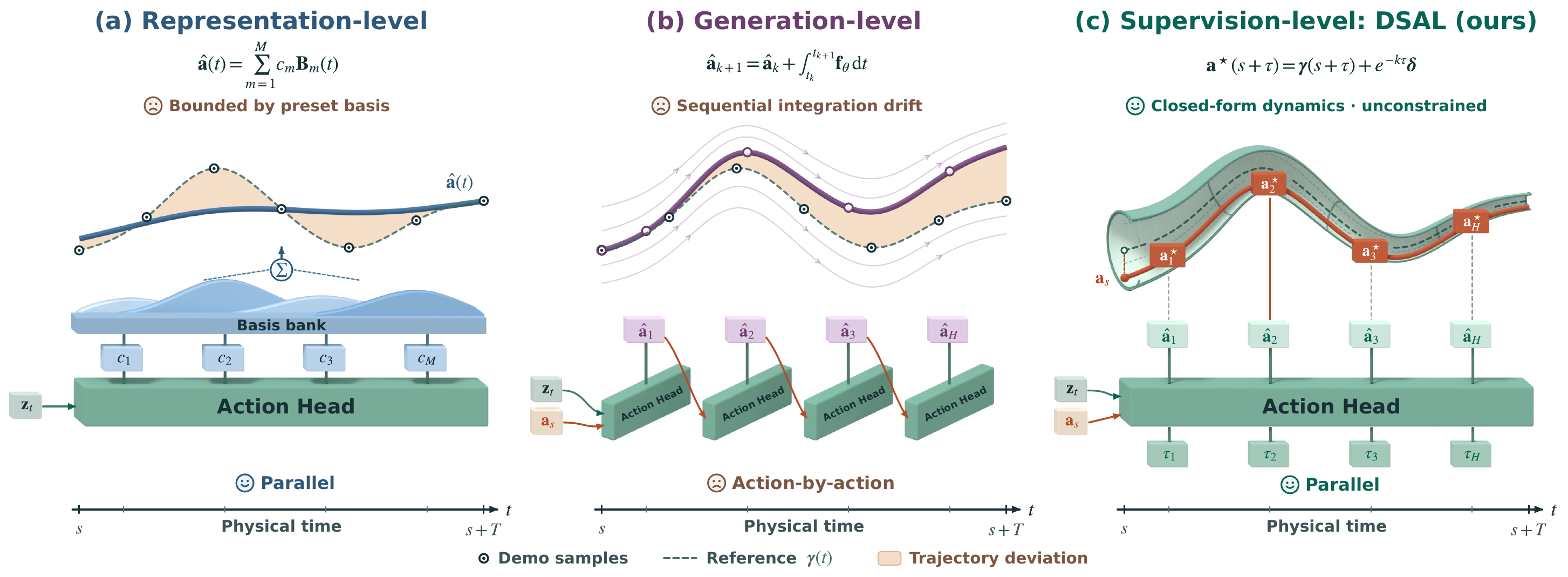}
\caption{Conceptual comparison of three levels at which continuous-time inductive bias enters action learning. Centered on the same policy Action Head over a shared physical time window $t \in [s, s+T]$, the three panels contrast action generation relative to discrete demonstration samples and the reference trajectory $\boldsymbol{\gamma}(t)$: (a)~Representation-level methods predict $M$ basis coefficients $c_1,\dots,c_M$ in parallel over the physical time window to linearly combine prescribed basis functions $\hat{\mathbf{a}}(t)=\sum_{m=1}^{M} c_m \mathbf{B}_m(t)$, bounding output shapes to the prescribed basis space; (b)~Generation-level methods invoke the action head repeatedly action by action along physical time to sequentially integrate a local velocity field $\mathbf{f}_\theta$, incurring temporally sequential rollout and cumulative drift; (c)~Supervision-level (DSAL, ours) encodes continuous tracking dynamics directly into closed-form analytic training targets $\mathbf{a}^\star(s+\tau)=\boldsymbol{\gamma}(s+\tau)+e^{-k\tau}\boldsymbol{\delta}$, supporting parallel generation of future action chunks while leaving action-head expressiveness unconstrained.}
\label{fig:inductive_bias}
\end{figure*}

In summary, our main contributions are threefold:
\begin{itemize}
\item \textbf{Supervision-level continuous action learning}: We propose that the continuous dynamical evolution of actions is a more fundamental learning object than discrete samples and place continuous-time inductive bias at the supervision level, forming a new paradigm beyond representation- and generation-level pathways.
\item \textbf{Analytic dynamics supervision}: Closed-form ODE solutions directly provide integration-error-free supervision targets, removing basis constraints and sequential integration so general policies generate action chunks in parallel via a batched forward pass.
\item \textbf{Cross-architecture and real-robot validation}: Simulation and real-robot experiments across visuomotor, VLA, and WAM policies demonstrate consistent gains in accuracy, generalization, efficiency, speed, and smoothness, while mechanistic analyses confirm learned continuous dynamics.
\end{itemize}

\section{Related Work}
\label{sec:related}

\textbf{Discrete-Time Action Learning.} Robot imitation learning has long relied on discrete-time action samples as supervision targets~\cite{mandlekar2022what,shafiullah2022behavior} across visuomotor policies~\cite{zhao2023act,chi2023diffusionpolicy,ze2024diffusionpolicy3d,jia2026a2a}, VLA models~\cite{brohan2023rt1,brohan2023rt2,openx2024embodiment,ghosh2024octo,kim2025openvla,liu2025rdt,pertsch2025fast,kim2025finetuning,black2025pi0,black2025pi05,zuo2026deltaflow}, and WAMs~\cite{du2023unipi,yuan2026fastwam,zhang2026imagewam}. To mitigate abrupt jumps when switching between adjacent action chunks during continuous execution, Real-Time Chunking~\cite{black2025rtc} guides subsequent predictions at inference time using action prefixes already committed to execution, whereas Training-Time Action Conditioning~\cite{black2025trainingtimertc} conditions the policy on previously executed actions during training. Although these methods effectively improve inter-chunk transitions, the object of learning itself remains action values at discrete time positions, leaving the policy's representation of temporal evolution unchanged. By contrast, DSAL shifts the object of learning directly from discrete action samples to the continuous dynamical evolution of actions, overcoming the limitations of the discrete paradigm at the root of training supervision rather than through execution-level post-processing.

\textbf{Continuous-Time Action Learning.} Existing explorations that bring continuous-time structure into action learning follow two pathways, each facing an inherent structural trade-off (Fig.~\ref{fig:inductive_bias}). Representation-level approaches---including splines~\cite{tian2026splinepolicy}, B-splines~\cite{han2026bsplinepolicy}, neural implicit action fields~\cite{sitzmann2020siren,liu2026niaf}, and ABPolicy~\cite{yang2026abpolicy}---guarantee smooth trajectories through structured output parameterizations, yet pay for smoothness with reduced degrees of freedom in action expression, remaining bounded by the shapes of a prescribed basis function family~\cite{paraschos2013probabilistic}. Generation-level approaches---including ODE Policy~\cite{jia2026odepolicy}, ODEAction~\cite{wang2026odeaction}, and Streaming Flow Policy~\cite{jiang2025streamingflow}---fit a local rate-of-change field in action space and generate actions sequentially via numerical integration~\cite{chen2018neural}, yet sacrifice inference parallelism and suffer from error accumulation across integration steps. Departing from both lines, DSAL places continuous-time inductive bias at the supervision level for the first time: continuous dynamics is written directly into training supervision targets via its analytic solution, simultaneously removing representation-level basis constraints and generation-level sequential integration bottlenecks while preserving architectural generality and parallel action-chunk generation.

\section{Method}
\label{sec:method}

\subsection{Problem Formulation}
\label{sec:formulation}

Given a discretely sampled expert demonstration sequence $\mathcal{D} = \{(t_i, a_i)\}_{i=0}^{N}$, we model the continuous dynamical evolution of actions in physical time via the following ordinary differential equation:
\begin{equation}
\frac{da(t)}{dt} = \dot{\gamma}(t) + k\bigl(\gamma(t) - a(t)\bigr), \quad a(s) = a_s .
\label{eq:ode}
\end{equation}
Here $\gamma(t)$ is the continuous action curve obtained by piecewise linear interpolation between adjacent demonstration nodes, $a(t)$ denotes the action at physical time $t$, $a_s$ is the initial action at starting time $s$, and $k > 0$ controls the exponential decay rate of the initial-action deviation. On the right-hand side, the first term drives the action forward along the continuous trend of the demonstration, while the second imposes an exponential convergence constraint proportional to the discrepancy between the current action and the demonstration curve~\cite{khansarizadeh2011learning,ijspeert2013dynamical,saveriano2023dynamic}. Action variables in training and loss computation are expressed in the normalized action space used by the policy.

Generating actions by numerically integrating this equation would require step-by-step recursion along the time axis~\cite{chen2018neural,jia2026odepolicy}: every step would depend on the output of the preceding step, precluding parallel computation while compounding both numerical truncation errors and model prediction errors over time.

\subsection{Analytic Solution}
\label{sec:analytic}

Because Eq.~\eqref{eq:ode} is linear in the action $a$, it admits a closed-form analytic solution. Defining $e(t) = a(t) - \gamma(t)$ reduces Eq.~\eqref{eq:ode} to $\dot{e}(t) = -ke(t)$, whose direct integration yields the exact action at any instant $t \ge s$:
\begin{equation}
a(t) = \gamma(t) + e^{-k(t-s)}\bigl[a_s - \gamma(s)\bigr].
\label{eq:analytic}
\end{equation}

This analytic solution carries three direct implications for algorithm design. First, when the initial action coincides with the demonstration node, the target naturally matches the demonstration, whereas under general initial actions the target converges exponentially toward the continuous demonstration curve. Second, given any initial action $a_s$, the exact target at any future query time $t$ can be evaluated independently without passing through intermediate instants. Third, the analytic solution directly provides the exact evolution target free of integration error. Consequently, the continuous dynamical law of actions translates directly into training supervision signals, obviating any need for indirect approximation via numerical integration at inference time.

\subsection{Dynamics-Supervised Learning}
\label{sec:supervision}

During training, we segment expert demonstrations into fixed-length action windows. For each training window, taking its starting instant $s$ as the time origin, we define the relative time offset $\tau = t - s$. Conditioned on the current observation condition $c$, the initial action $a_s$, and the query time $\tau$, the action prediction network outputs the predicted action in a residual increment form:
\begin{equation}
S_\theta(c, a_s, \tau) = a_s + \frac{\tau}{\Delta t_0} \cdot R_\theta(c, a_s, \tau),
\label{eq:param}
\end{equation}
where $R_\theta$ denotes the time-conditioned action increment predicted by the network and $\Delta t_0$ is a fixed reference time scale. This parameterization inherently satisfies the boundary condition $S_\theta(c, a_s, 0) = a_s$.

To ensure that the network genuinely learns the continuous dynamical mapping characterized by Eq.~\eqref{eq:analytic} across the entire time interval, we apply an initial-action perturbation $\delta$ with a prescribed probability during training, setting $a_s = \gamma(s) + \delta$ and computing the corresponding analytic supervision target $a^*(\tau) = \gamma(s + \tau) + e^{-k\tau}\delta$ at any future query time $\tau$ via Eq.~\eqref{eq:analytic}. Distinct initial offsets $\delta$ induce a family of evolution trajectories governed by the same dynamical equation; minimizing loss simultaneously across all query times compels the network to internalize the continuous dynamical law underlying the entire trajectory family rather than memorize a single demonstration path.

For each training sample, we randomly draw $Q$ query times $\{\tau_j\}_{j=1}^{Q}$ within the reachable future time interval $\mathcal{T}_s$ inside the window, and independently evaluate their analytic targets $a_j^*$ via Eq.~\eqref{eq:analytic}. The training objective is a weighted mean squared error in the normalized action space:
\begin{equation}
\mathcal{L}_{\mathrm{sol}} = \mathbb{E}\left[\frac{\sum_{j=1}^{Q} m_j \left\| S_\theta(c, a_s, \tau_j) - a_j^* \right\|_W^2}{\sum_{j=1}^{Q} m_j}\right],
\label{eq:loss}
\end{equation}
where $m_j \in \{0, 1\}$ is a validity mask that excludes invalid padded positions at the tail of an action window, and $\|\cdot\|_W^2$ denotes the component-wise weighted squared error.

\subsection{Parallel Action Generation}
\label{sec:parallel}

At inference time, given the current observation condition $c$ and the initial action $a_s$ serving as the starting action---namely the current action or the last executed action from the preceding action chunk---the policy simply constructs the desired set of future physical query times $\mathcal{T}_H = \{\tau_1, \dots, \tau_H\}$, packs these queries into a batch, and generates the entire future action sequence simultaneously via a parallel batched forward pass:
\begin{equation}
\bigl[ S_\theta(c, a_s, \tau_1),\ \dots,\ S_\theta(c, a_s, \tau_H) \bigr].
\label{eq:infer}
\end{equation}

Because all query times share the same observation features and initial action while remaining mutually independent, the prediction at one instant never feeds recursively into the next. The network thus breaks free from the temporal serialization bottleneck of autoregressive decoding or numerical integration, directly outputting action sequences compatible with standard robot policy execution frameworks.

\section{Experiments}
\label{sec:experiments}

Guided by our scientific hypothesis, we systematically evaluate DSAL across four levels:
\begin{itemize}
\item \textbf{Sec.~\ref{sec:visuomotor}}: Comprehensive evaluation on visuomotor policies covering in-distribution and distribution-shift performance, data and parameter efficiency, training and inference speed, and motion quality;
\item \textbf{Sec.~\ref{sec:large}}: Scaling to large pretrained VLA models and WAMs to test cross-architecture transferability and scalability, alongside comparisons against external prefix-constraint methods tailored to mitigate inter-chunk discontinuities;
\item \textbf{Sec.~\ref{sec:realworld}}: Full physical validation across all three policy architectures on a real-robot platform;
\item \textbf{Sec.~\ref{sec:ablation}}: Ablation studies and mechanistic analyses verifying each component of our supervision design, comparing the three levels of continuous-time inductive bias, and probing what dynamical structure the network learns.
\end{itemize}

\begin{figure*}[!t]
\centering
\includegraphics[width=0.96\textwidth]{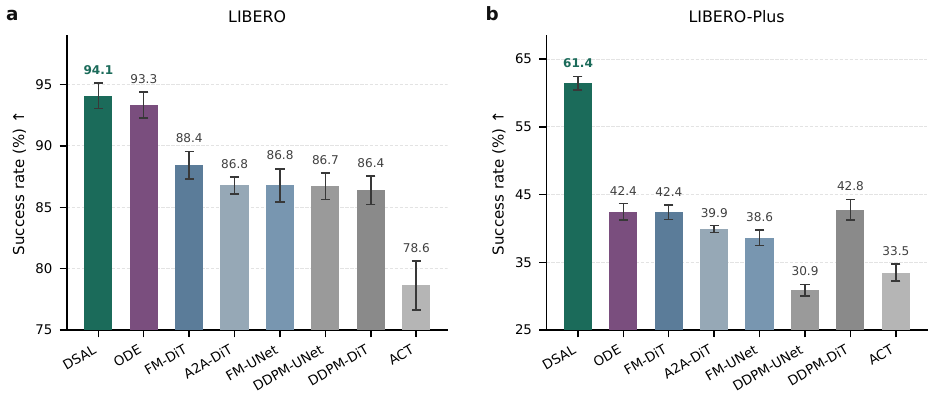}
\caption{Main visuomotor policy results. Three-seed performance of 8 methods across four LIBERO task suites (a) and 1,200 perturbation instances of LIBERO-Plus (b); bar heights and error bars denote the mean and standard deviation across three random seeds.}
\label{fig:main_visuomotor}
\end{figure*}

\begin{figure*}[!t]
\centering
\includegraphics[width=0.96\textwidth]{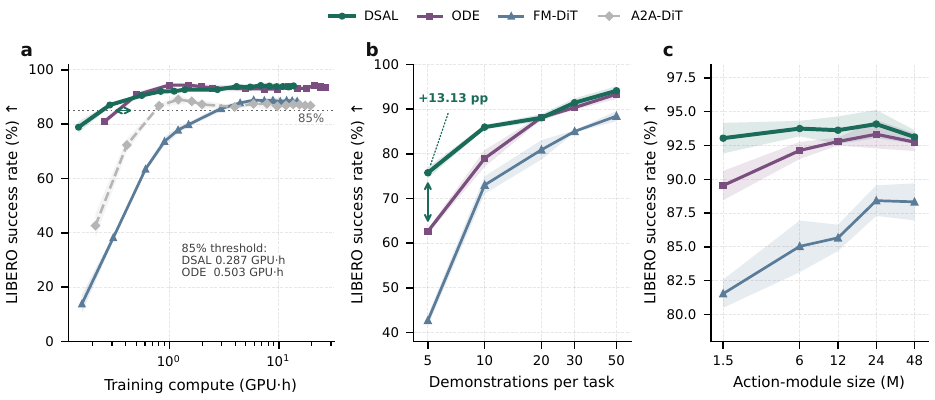}
\caption{Learning behavior. Training compute curves (a), data efficiency curves (b), and action-module parameter efficiency curves (c); solid lines and shaded bands denote the mean and standard deviation across three random seeds.}
\label{fig:learning_behavior}
\end{figure*}

\subsection{Experimental Setup}
\label{sec:setup}

\textbf{Simulation Benchmarks and Baselines.} Simulation experiments train policies jointly across 40 tasks spanning four LIBERO task suites~\cite{liu2023libero} and evaluate generalization under distribution shift on the LIBERO-Plus benchmark~\cite{fei2026liberoplus}. Baselines comprise the explicit ODE method ODE Policy~\cite{jia2026odepolicy} with RK4 numerical integration, flow-matching methods~\cite{lipman2023flow,liu2023rectified} FM-DiT~\cite{peebles2023dit} and FM-UNet~\cite{ronneberger2015unet}, diffusion policies~\cite{chi2023diffusionpolicy,ho2020ddpm} DDPM-DiT and DDPM-UNet, the action-chunking method ACT~\cite{zhao2023act}, and A2A-DiT~\cite{jia2026a2a}. Visuomotor policies are trained for 100 epochs with 50 demonstrations per task, an observation history and prediction horizon of 8, and a batch size of 32; main results report three random seeds across 200 evaluations per suite on standard LIBERO and 1,200 episodes spanning 6 non-language perturbation categories on LIBERO-Plus (Figs.~\ref{fig:main_visuomotor}--\ref{fig:efficiency}). The deviation decay rate is set to $k = 7.13\ \text{s}^{-1}$, corresponding to an exponential decay factor of 0.7 per 50 ms control step. Supervision ablations, representation-level comparisons, and mechanistic analyses follow a paired Seed-42 protocol. For large-scale model scaling, we adopt $\pi_{0.5}$~\cite{black2025pi05} as a representative VLA model and ImageWAM~\cite{zhang2026imagewam} as a representative WAM: the former compares six configurations---covering pretrained and randomly initialized full-capacity action experts as well as two external prefix-constraint counterparts~\cite{black2025rtc,black2025trainingtimertc}---trained for 3 epochs with a global batch size of 384 and evaluated over 400 episodes on standard LIBERO, with the four native configurations further evaluated over 2,008 episodes across all 7 perturbation categories including language on LIBERO-Plus; the latter compares six configurations spanning small-capacity and full-capacity action experts, trained for 10 epochs with a global batch size of 120 and evaluated over 1,000 episodes on standard LIBERO and 2,008 episodes across all 7 perturbation categories on LIBERO-Plus. All simulation training and inference run on NVIDIA A800 GPUs, with latency measured uniformly at batch size 1 using FP32 precision for visuomotor policies and $\pi_{0.5}$ and BF16 precision for ImageWAM, and action-head latency timed from cached observation features.

\textbf{Real-Robot Platform and Tasks.} Real-robot experiments are conducted on an AgileX PiPER robot platform across four representative tasks targeting distinct manipulation capabilities: Place Cup tests single-arm precision grasping and fine placement; Lift Pot examines narrow-handle alignment and dual-arm coordinated lifting; Handover Microphone probes dynamic inter-arm handover; and Organize Table assesses long-horizon sequential manipulation comprising placing an object into a pot, moving the pot to uncover a coaster, and placing a cup onto the coaster. Evaluations span all three policy architectures---visuomotor policies, VLA models, and WAMs---with 20 trials per method per task under randomized target object positions, backgrounds, lighting, and initial placements. In addition, for the VLA architecture we introduce an out-of-distribution generalization suite covering 10 object and scene variations with 5 trials each, bringing the total real-robot evaluation campaign to 820 episodes. Real-robot metrics comprise task success rate, root-mean-square jerk (RMS jerk) computed from measured end-effector trajectories, and inference latency.

\subsection{Core Evaluation: Visuomotor Policy}
\label{sec:visuomotor}

\textbf{In-Distribution Leadership and Strong Distribution-Shift Generalization.} Under an identical visuomotor backbone and training budget, DSAL attains a 94.08\% mean success rate on standard LIBERO---the highest among all eight compared methods---clearly outperforming discrete-action baselines and surpassing the explicit ODE method~\cite{jia2026odepolicy} (Fig.~\ref{fig:main_visuomotor}a). On the more challenging LIBERO-Plus distribution-shift benchmark, the advantage of taking continuous action dynamics as a more fundamental object of learning emerges clearly: DSAL achieves a 61.44\% mean success rate, exceeding the 42.44\% of the explicit ODE baseline by 19.00 percentage points and leading consistently across all four task suites and all three random seeds (Fig.~\ref{fig:main_visuomotor}b). Shifting supervision from discrete sample points to continuous dynamical evolution in physical time thus enables the policy to capture underlying dynamical laws rather than local path memorization, conferring markedly stronger generalization under environmental and visual distribution shifts.

\textbf{Convergence Speed, Data Efficiency, and Parameter Efficiency.} Sharing a unified continuous dynamical supervision target makes learning itself markedly easier (Fig.~\ref{fig:learning_behavior}). Training curves show that when first surpassing the 85\% success threshold at epoch 2, DSAL consumes only 0.287 GPU$\cdot$h compared with 0.503 GPU$\cdot$h for the explicit ODE baseline---cutting compute cost by approximately 43\%---while outperforming explicit ODE in both early convergence speed and final converged accuracy, and maintaining a wide margin over discrete-action baselines throughout training (Fig.~\ref{fig:learning_behavior}a). In data efficiency, DSAL maintains a sustained advantage across the entire data regime from 50 down to 5 demonstrations per task, with particularly pronounced gains under scarce demonstrations, outperforming the explicit ODE baseline by 13.13 percentage points at just 5 demonstrations per task (Fig.~\ref{fig:learning_behavior}b). In parameter efficiency, systematically scaling action-module capacity while holding the observation encoder identical, DSAL achieves the highest success rate among all compared methods across every capacity tier from 48M down to 1.5M: even when compressed to 1.5M parameters, DSAL retains a 93.04\% success rate---a drop of only 1.04 percentage points from its 24M configuration, still exceeding the 88.42\% best accuracy achieved by any discrete-action baseline at full 24M capacity (Fig.~\ref{fig:learning_behavior}c).

\begin{figure*}[!t]
\centering
\includegraphics[width=0.95\textwidth]{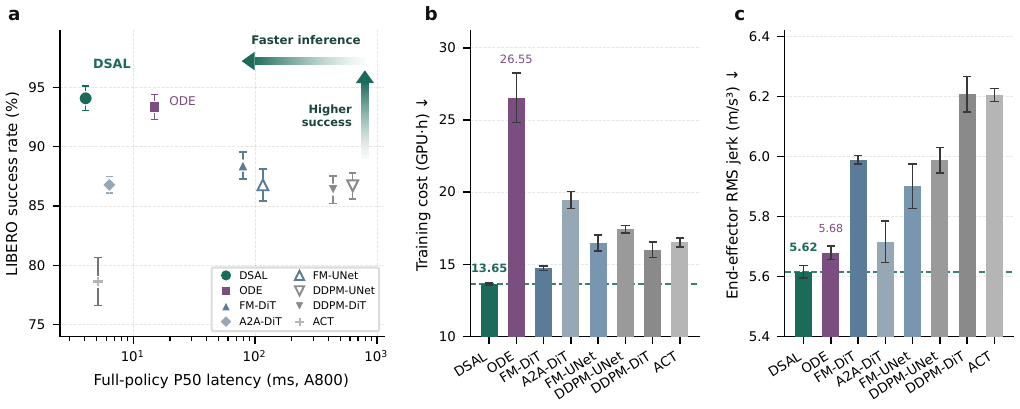}
\caption{Visuomotor policy computational efficiency and motion quality. (a)~Pareto frontier of LIBERO success rate versus NVIDIA A800 full-policy P50 latency, with vertical error bars showing standard deviation across three random seeds; DSAL accelerates inference by 3.68$\times$ over explicit ODE and 19.5$\times$ over FM-DiT. (b)~Total training compute cost and standard deviation across three random seeds under identical update counts. (c)~End-effector RMS jerk and inter-seed standard deviation across three random seeds.}
\label{fig:efficiency}
\end{figure*}

\textbf{Computational Efficiency and Motion Smoothness.} Freed from step-by-step recursion along physical time, DSAL supports parallel action-chunk generation, preserving high computational efficiency while learning continuous dynamics so that accuracy, efficiency, and motion quality improve together rather than trading off against one another (Fig.~\ref{fig:efficiency}). Over an identical number of optimizer updates, total training cost for DSAL is 13.65 GPU$\cdot$h, a 48.6\% reduction relative to the 26.55 GPU$\cdot$h required by the explicit ODE baseline (Fig.~\ref{fig:efficiency}b). At inference time, relative to the explicit ODE baseline, DSAL reduces action-head latency by 12.56$\times$ and full-policy latency by 3.68$\times$, requiring only 4.064 ms per full-policy action-chunk planning call---19.5$\times$ faster than native FM-DiT (Fig.~\ref{fig:efficiency}a). Concurrently, DSAL achieves an end-effector trajectory RMS jerk of 5.615 m/s$^3$, the lowest among all eight compared policies (Fig.~\ref{fig:efficiency}c).

\begin{figure*}[!t]
\centering
\includegraphics[width=0.91\textwidth]{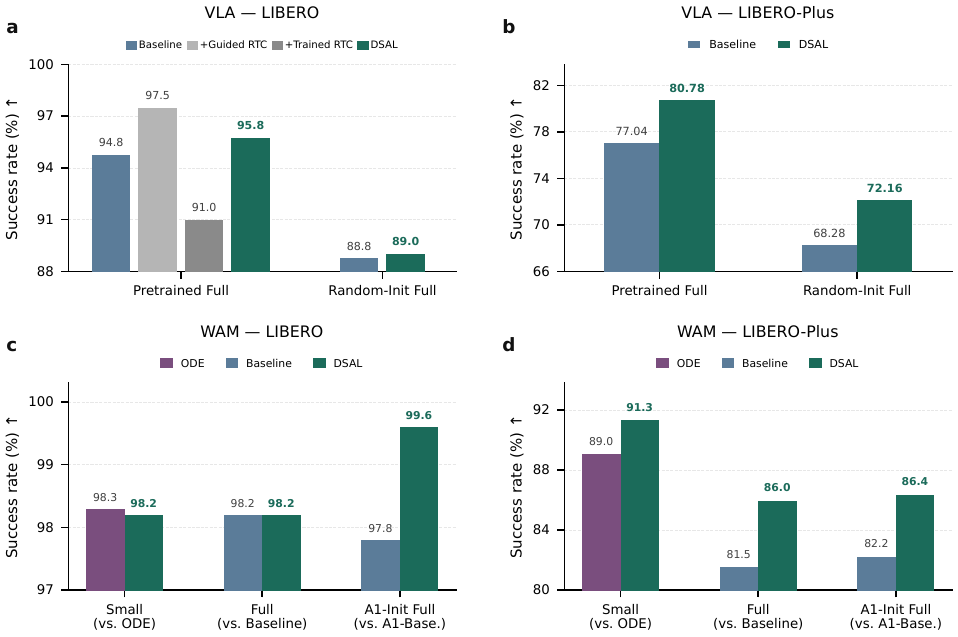}
\caption{Task success rates of large pretrained models on LIBERO and LIBERO-Plus. (a)~VLA (represented by $\pi_{0.5}$) success rates on LIBERO (epoch 3), covering pretrained and randomly initialized full-capacity configurations alongside external prefix-constraint counterparts, where Guided RTC and Trained RTC (i.e., Training-Time RTC, abbreviated henceforth) follow their native asynchronous protocol replanning every 4 steps with latency-matched prefix delay $d=2$; full $d \in \{0, 1, 2\}$ comparisons are provided in Appendix~\ref{app:rtc}. (b)~VLA success rates on LIBERO-Plus (epoch 3). (c)~WAM (represented by ImageWAM) success rates on LIBERO (epoch 10), spanning small-capacity, full-capacity, and InternData-A1-initialized configurations. (d)~WAM success rates on LIBERO-Plus (epoch 10).}
\label{fig:large_sr}
\end{figure*}

\begin{figure*}[!t]
\centering
\includegraphics[width=0.98\textwidth]{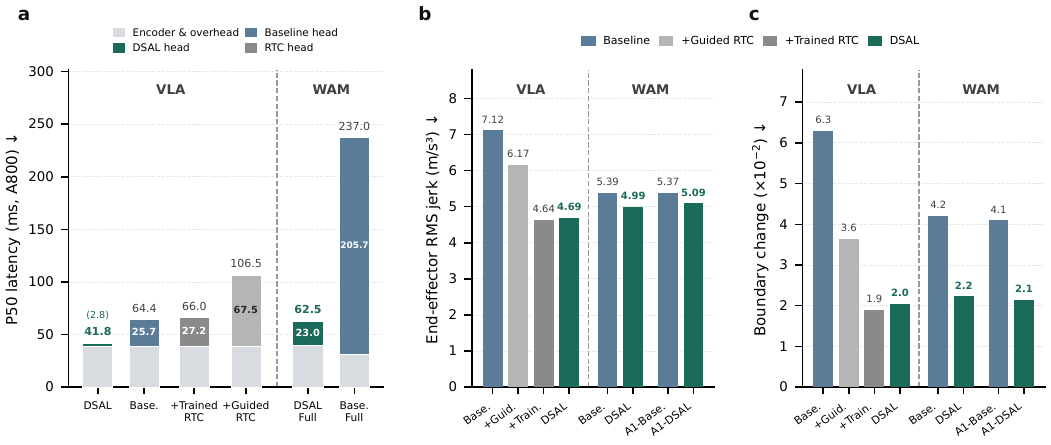}
\caption{Inference latency breakdown and execution quality of large pretrained models. (a)~NVIDIA A800 full-policy P50 latency breakdown, where light-gray lower segments denote shared encoder and pre/post-processing overhead and upper colored or grayscale segments denote action-head latency; the VLA DSAL action head takes only 2.8 ms, annotated in parentheses above the bar. DSAL accelerates the action head by 9.17$\times$ on VLA ($\pi_{0.5}$) and 8.93$\times$ on WAM (ImageWAM), while accelerating the full policy by 1.54$\times$ and 3.79$\times$ over the respective baselines and by 2.55$\times$ over VLA Guided RTC. Execution quality on standard LIBERO measured by (b)~end-effector RMS jerk and (c)~inter-chunk boundary command change ($\times 10^{-2}$). Both VLA external prefix-constraint baselines use the same native asynchronous protocol ($s=4, d=2$) as in Fig.~\ref{fig:large_sr}.}
\label{fig:large_quality}
\end{figure*}

\subsection{Cross-Architecture Scaling: Large Pretrained Models}
\label{sec:large}

Because DSAL places continuous dynamics at the supervision level and supports parallel action-chunk generation, it scales directly to large pretrained models with modest computational overhead, bypassing the inference bottleneck that step-by-step integration imposes on large action experts.

\textbf{Vision-Language-Action Models.} Integrated into the full-scale pretrained $\pi_{0.5}$ action expert~\cite{black2025pi05}, DSAL achieves a 95.75\% success rate on standard LIBERO and 80.78\% on LIBERO-Plus, ranking first among all native configurations and outperforming the 77.04\% of the pretrained baseline by 3.74 percentage points under distribution shift (Figs.~\ref{fig:large_sr}a,~\ref{fig:large_sr}b). Inference efficiency and execution quality improve simultaneously: relative to the pretrained baseline, action-head inference accelerates by 9.17$\times$ and full-policy inference by 1.54$\times$ (Fig.~\ref{fig:large_quality}a), accompanied by marked reductions in both end-effector RMS jerk and inter-chunk boundary command change (Figs.~\ref{fig:large_quality}b,~\ref{fig:large_quality}c). Even when pretrained weights are removed and training starts from random initialization, the equal-capacity DSAL configuration still outperforms its corresponding baseline by 3.88 percentage points on LIBERO-Plus, confirming that the gain stems from the supervision paradigm itself rather than a particular initialization (Fig.~\ref{fig:large_sr}b).

Although DSAL is not specifically designed for action trajectory smoothness, we further compare it against asynchronous prefix-constraint methods tailored to mitigate inter-chunk discontinuities in discrete-action frameworks, including inference-time prefix guidance (Guided RTC)~\cite{black2025rtc} and training-time prefix conditioning (Trained RTC)~\cite{black2025trainingtimertc}. Under their native asynchronous execution protocol, the controller initiates replanning early every 4 steps in 20 Hz simulation---doubling both observation and replanning frequency relative to native synchronous execution---while conditioning on $d=2$ committed prefix steps matched to their actual inference latency. Even so, DSAL running under plain native synchronous execution---replanning every 8 steps without any external prefix constraint---exhibits a compelling overall advantage: each action-chunk planning call takes only 41.83 ms, well below the 50 ms single-step control period, satisfying real-time control directly without asynchronous lookahead masking while running 1.58$\times$ and 2.55$\times$ faster than Trained RTC and Guided RTC, respectively (Fig.~\ref{fig:large_quality}a). In task accuracy and smoothness, native DSAL substantially outperforms Trained RTC on standard LIBERO at 95.75\% versus 91.00\% while achieving comparable end-effector RMS jerk and inter-chunk boundary command change (Figs.~\ref{fig:large_sr}a,~\ref{fig:large_quality}b,~\ref{fig:large_quality}c). While Guided RTC reaches 97.50\% in simulation by leveraging twice the replanning frequency alongside inference-time gradient guidance, it incurs a 2.55$\times$ latency penalty and noticeably rougher motion---a high-latency cost that translates into a sharp performance drop during closed-loop execution on the real robot.

\textbf{World Action Models.} On the world action model architecture represented by ImageWAM~\cite{zhang2026imagewam}, DSAL demonstrates equally robust cross-architecture transferability (Figs.~\ref{fig:large_sr}c,~\ref{fig:large_sr}d). In the small-capacity action-expert configuration, DSAL outperforms the explicit ODE baseline~\cite{jia2026odepolicy} on LIBERO-Plus at 91.33\% versus 89.04\%, while running faster and producing smoother motion. On the FLUX.2-initialized~\cite{bfl2025flux2} full-capacity action expert, DSAL matches the baseline model on standard LIBERO at 98.20\% and surpasses the baseline's 81.52\% on LIBERO-Plus with 85.96\%, a gain of 4.43 percentage points, while accelerating action-head and full-policy inference by 8.93$\times$ and 3.79$\times$, respectively (Fig.~\ref{fig:large_quality}a). On the InternData-A1-initialized~\cite{tian2026interndataa1} full-capacity action expert, DSAL attains the highest standard LIBERO success rate of 99.60\% and leads its matched baseline model on LIBERO-Plus at 86.35\% versus 82.22\%, an improvement of 4.13 percentage points. Across both full-capacity configurations, end-effector RMS jerk and inter-chunk boundary command change decrease simultaneously (Figs.~\ref{fig:large_quality}b,~\ref{fig:large_quality}c).

\begin{figure*}[!t]
\centering
\includegraphics[width=\textwidth]{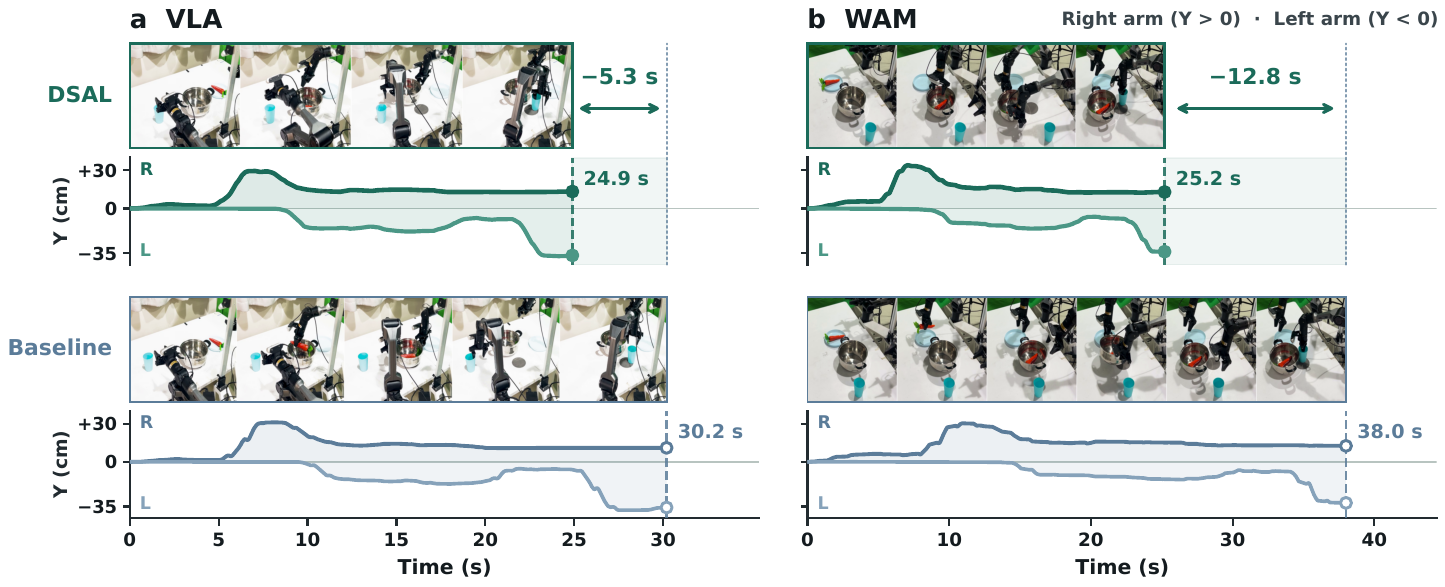}
\caption{Execution sequences and physical-time end-effector trajectories on the real-robot long-horizon Organize Table task. Side-by-side comparison of representative complete successful episodes for (a)~VLA ($\pi_{0.5}$) and (b)~WAM (ImageWAM), strictly aligned 1:1 along physical time between equidistant continuous keyframe strips above and measured dual-arm lateral end-effector displacement curves below (right arm $Y>0$ above zero, left arm $Y<0$ below zero). Compared with baselines, DSAL shortens single-episode completion time by 5.3 s on VLA (24.9 s vs.\ 30.2 s) and by 12.8 s on WAM (25.2 s vs.\ 38.0 s), exhibiting smoother and more coherent dual-arm coordinated motion.}
\label{fig:realworld_qual}
\end{figure*}

\begin{figure*}[!t]
\centering
\includegraphics[width=0.96\textwidth]{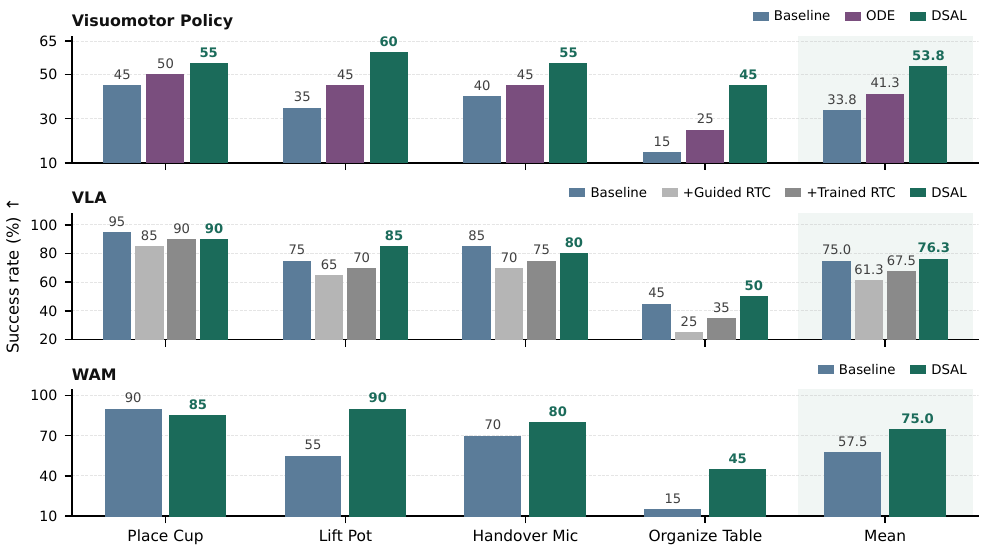}
\caption{Real-robot task success rates across three policy architectures. Comparison of Visuomotor Policy, VLA ($\pi_{0.5}$), and WAM (ImageWAM) across four manipulation tasks and the task mean, with 20 evaluation trials per task.}
\label{fig:realworld_sr}
\end{figure*}

\begin{figure*}[!t]
\centering
\includegraphics[width=0.98\textwidth]{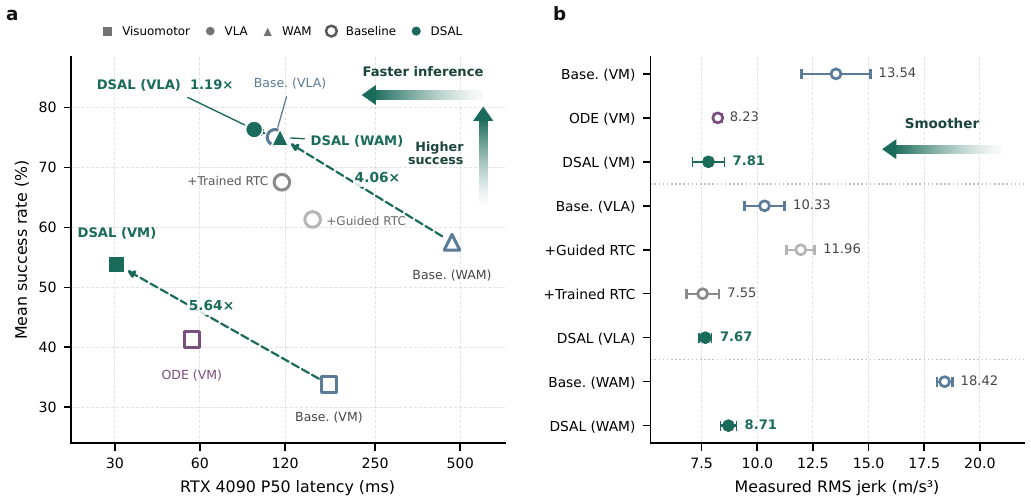}
\caption{Real-robot inference efficiency and motion smoothness. (a)~Mean task success rate versus RTX 4090 server-side action-chunk planning P50 latency, where marker shapes distinguish policy architectures, open and filled markers denote baselines and DSAL, respectively, and dashed arrows indicate DSAL speedups over each architecture's baseline. (b)~Cross-trajectory mean and standard deviation of measured end-effector RMS jerk on the long-horizon Organize Table task.}
\label{fig:realworld_eff}
\end{figure*}

\subsection{Real-Robot Experiments}
\label{sec:realworld}

To validate the comprehensive effectiveness of DSAL in the physical world, we systematically evaluate visuomotor policies, VLA models, and WAMs on an AgileX PiPER real-robot platform (Figs.~\ref{fig:realworld_qual}--\ref{fig:realworld_eff}). As illustrated in Fig.~\ref{fig:realworld_qual}, during physical execution of the three-stage long-horizon Organize Table task, DSAL produces noticeably smoother and more coherent dual-arm end-effector trajectories while substantially shortening single-episode completion time; complete multi-frame execution sequences across all four tasks are shown in Appendix Fig.~\ref{fig:app_sequences}. Quantitative results (Figs.~\ref{fig:realworld_sr},~\ref{fig:realworld_eff}) further demonstrate simultaneous improvements in task success rate, inference speed, and motion smoothness across all three policy architectures:
\begin{itemize}
\item \textbf{Visuomotor Policy}: Taking FM-DiT as the baseline, DSAL achieves a 53.8\% mean task success rate, surpassing the baseline's 33.8\% by 20.00 percentage points while also clearly outperforming the 41.3\% of the explicit ODE baseline~\cite{jia2026odepolicy} (Fig.~\ref{fig:realworld_sr}); RTX 4090 server-side inference accelerates by 5.64$\times$ over the baseline (Fig.~\ref{fig:realworld_eff}a), and measured end-effector RMS jerk drops from 13.54 to 7.81 m/s$^3$ (Fig.~\ref{fig:realworld_eff}b).
\item \textbf{Vision-Language-Action Model}: Represented by $\pi_{0.5}$~\cite{black2025pi05}, DSAL attains the highest mean task success rate of 76.3\%, outperforming the 75.0\% of the pretrained baseline policy, 67.5\% of Trained RTC~\cite{black2025trainingtimertc}, and 61.3\% of Guided RTC~\cite{black2025rtc} (Fig.~\ref{fig:realworld_sr}); inference runs 1.19$\times$ faster than the baseline policy and 1.61$\times$ faster than Guided RTC (Fig.~\ref{fig:realworld_eff}a), while measured RMS jerk drops from 10.33 for the baseline policy and 11.96 for Guided RTC down to 7.67 m/s$^3$---matching the 7.55 m/s$^3$ smoothness tier of Trained RTC with smaller cross-trajectory variance (Fig.~\ref{fig:realworld_eff}b)---and shortening mean effective motion duration on the long-horizon Organize Table task from 30.93 s to 25.73 s. Consistent with simulation, even against asynchronous prefix-constraint methods specifically engineered for discrete inter-chunk stitching, native DSAL delivers superior overall accuracy, real-time responsiveness, and execution stability on physical hardware. Across 10 out-of-distribution object and scene tests designed specifically for this architecture, DSAL likewise retains generalization on par with the pretrained baseline model; detailed evaluation setups and scenes are presented in Appendix~\ref{app:ood} and Fig.~\ref{fig:app_ood}.
\item \textbf{World Action Model}: Represented by ImageWAM~\cite{zhang2026imagewam}, DSAL reaches a 75.0\% mean task success rate, improving over the baseline's 57.5\% by 17.50 percentage points and tripling full-task completion on the long-horizon Organize Table task from 15.0\% to 45.0\% (Fig.~\ref{fig:realworld_sr}); concurrently, inference accelerates by 4.06$\times$ relative to the baseline (Fig.~\ref{fig:realworld_eff}a), measured end-effector RMS jerk is cut by more than half from 18.42 to 8.71 m/s$^3$ (Fig.~\ref{fig:realworld_eff}b), and mean effective motion duration on the long-horizon Organize Table task decreases from 47.17 s to 30.82 s.
\end{itemize}

\begin{figure*}[!t]
\centering
\includegraphics[width=0.98\textwidth]{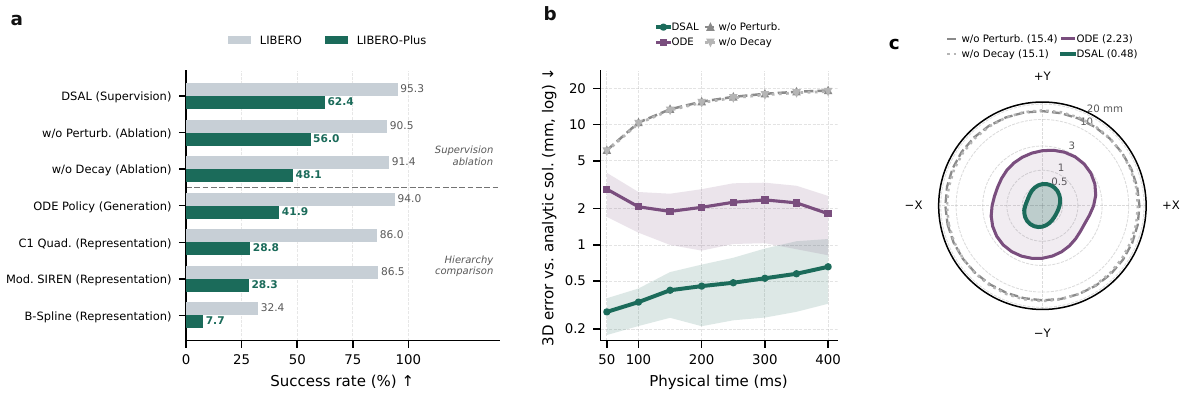}
\caption{Ablation studies and dynamical mechanistic analysis. (a)~Paired Seed-42 comparison on LIBERO and LIBERO-Plus covering supervision-component ablations (unperturbed variant w/o Perturb.\ and persistent-offset variant w/o Decay) and the three levels of continuous-time inductive bias (supervision-level DSAL, generation-level explicit ODE, and representation-level C1 piecewise quadratic / modulated SIREN / adaptive B-spline). (b)~3D deviation RMSE between predicted 3D displacements and the theoretical analytic distribution from 50 to 400 ms under a 20 mm 3D initial-action offset on a held-out demonstration, plotted on a logarithmic vertical axis to span orders-of-magnitude differences; shaded bands for DSAL and ODE denote the 10th to 90th percentiles across 169 overlapping windows. (c)~Log-polar profile of 3D error across 32 horizontal perturbation directions, with overall 3D RMSE in millimeters reported in parentheses in the legend.}
\label{fig:ablation}
\end{figure*}

\subsection{Ablation Studies and Mechanistic Analysis}
\label{sec:ablation}

\textbf{Supervision Design Ablation.} DSAL combines initial-action perturbation with exponential deviation decay (Fig.~\ref{fig:ablation}a, upper section). Removing the exponential decay term yields a persistent-offset variant that holds initial deviations constant over time, whereas removing initial-action perturbation yields an unperturbed variant that fits future expert actions solely from clean demonstration starts; either omission causes a pronounced drop in LIBERO-Plus success rate---falling from 62.42\% for full DSAL to 48.08\% and 56.00\%, respectively---accompanied by concurrent declines on standard LIBERO. Both ingredients are essential and jointly constitute an effective continuous dynamics-supervised design.

\textbf{At Which Level Should Continuous-Time Inductive Bias Be Placed?} Within the exact same visuomotor framework, backbone network, and training budget, we instantiate continuous-time structure across each of the three levels categorized in this work (Fig.~\ref{fig:ablation}a, lower section): representation-level methods---C1 piecewise quadratic curves~\cite{tian2026splinepolicy} and modulated SIREN~\cite{sitzmann2020siren,liu2026niaf}---fall below 30\% on LIBERO-Plus at 28.83\% and 28.25\%, respectively, while adaptive B-splines~\cite{han2026bsplinepolicy} drop further to 7.67\%; the generation-level explicit ODE baseline~\cite{jia2026odepolicy} reaches 41.92\%; and DSAL, placing continuous dynamics at the supervision level, reaches 62.42\%. Representation-level methods enforce rigid functional forms on output trajectories, and generation-level methods enforce sequential integration pathways---both imposing hard structural constraints at inference time. Placing the inductive bias at the supervision level constrains only the learning objective itself, allowing the network to absorb the underlying dynamical law without sacrificing expressiveness or parallelism, and thereby achieving the strongest performance.

\textbf{What Does the Network Actually Learn?} To test whether the policy genuinely internalizes the three-dimensional continuous dynamical distribution prescribed by the analytic solution, we apply a 20 mm 3D initial-action offset to the initial actions of a held-out demonstration while holding its observations fixed---which, by Eq.~\eqref{eq:analytic}, corresponds in 3D space to an isotropic exponentially contracting distribution. Measuring the 3D deviation RMSE between each method's predicted 3D displacement vector and the theoretical analytic distribution across 50 to 400 ms (Fig.~\ref{fig:ablation}b) reveals that DSAL maintains sub-millimeter error throughout the entire time window, achieving an overall 3D RMSE of just 0.48 mm, or 2.4\% of the initial offset. By contrast, the explicit ODE baseline incurs an error of 2.23 mm---approximately 4.6$\times$ higher than DSAL---while the two ablation variants lacking decay or perturbation surge to 15.13 and 15.41 mm, more than an order of magnitude higher. Examining the 3D error profile across 32 horizontal directions (Fig.~\ref{fig:ablation}c) further shows that DSAL remains uniformly tightly contracted within the innermost ring between 0.41 and 0.55 mm across every direction, substantially tighter than the 1.59 to 2.90 mm of the explicit ODE baseline and the 14.3 to 16.4 mm of the ablation variants. This directly confirms that the network learns not an empirical direction-specific heuristic, but a three-dimensional continuous dynamical distribution tightly aligned with the analytic solution.

\section{Conclusion}
\label{sec:conclusion}

We have proposed and validated the thesis that the continuous dynamical evolution of actions in physical time is a more fundamental and effective object of learning than discrete action samples, introducing---to the best of our knowledge for the first time---Dynamics-Supervised Continuous Action Learning (DSAL), which places continuous-time inductive bias at the supervision level. By turning the closed-form analytic solution of an ordinary differential equation directly into training supervision targets at arbitrary query times, DSAL enables general policy networks to learn underlying continuous action dynamics without restrictive trajectory parameterizations or sequential numerical integration, generating future action chunks in parallel via a batched forward pass at inference time. Extensive simulation and real-robot experiments across visuomotor policies, VLA models, and WAMs corroborate our scientific hypothesis: DSAL simultaneously improves task success rate, sample and parameter efficiency, generalization under distribution shift, motion smoothness, and inference speed. Ablation studies and mechanistic analyses further confirm the effectiveness of our supervision design and demonstrate that predicted trajectories match the theoretical analytic distribution within sub-millimeter precision across 3D space and all spatial directions---establishing supervision-level continuous dynamics as an effective learning paradigm for robot manipulation policies.

\clearpage
\bibliographystyle{unsrtnat}
\bibliography{references}

\clearpage
\appendices

\renewcommand{\thesection}{\Alph{section}}
\renewcommand{\thesubsection}{\thesection.\arabic{subsection}}
\renewcommand{\thesubsectiondis}{\thesection.\arabic{subsection}}
\renewcommand{\thefigure}{A\arabic{figure}}
\setcounter{figure}{0}
\makeatletter
\renewcommand{\fnum@table}{Table~\thetable}
\makeatother

\section{Model Architectures and Training Implementation Details}
\label{app:arch}

\subsection{Policy Architecture Configurations Across Three Families}
\label{app:arch_families}

Because DSAL places continuous dynamical inductive bias at the supervision level without imposing structural constraints on backbone networks or output parameterizations, it adapts directly to three mainstream families of robot policy architectures. In our simulation benchmarks, the three architectures are configured as follows:
\begin{itemize}
\item \textbf{Visuomotor Policy}: A ResNet-18~\cite{he2016resnet} visual encoder with GroupNorm~\cite{wu2018groupnorm} processes an 8-frame image history and fuses language task conditioning with proprioceptive robot state to form the observation feature $c$. The action prediction head is a 4-layer conditional FiLM-MLP~\cite{perez2018film} with hidden width 1,732 and approximately 24M nominal parameters. For parameter-efficiency experiments, scaling the hidden width of the action head systematically spans five capacity tiers---1.5M, 6M, 12M, 24M, and 48M---with query times $\tau$ normalized by the 0.40 s prediction horizon.
\item \textbf{Vision-Language-Action Model}: Represented by $\pi_{0.5}$~\cite{black2025pi05}, we retain the pretrained vision-language backbone and full-scale action expert, replacing only the native action generation objective with DSAL's analytic-solution supervision target. At inference time, the model queries 8 future action targets in parallel at 20 Hz and dispatches them through the identical outer controller.
\item \textbf{World Action Model}: Represented by ImageWAM~\cite{zhang2026imagewam}, we jointly fine-tune the vision-action backbone initialized from FLUX.2~\cite{bfl2025flux2} or InternData-A1~\cite{tian2026interndataa1} while freezing the VAE and text encoder. Experiments cover both a small-capacity action head and the full-scale action Transformer, querying 12 future action targets in parallel at 20 Hz during inference.
\end{itemize}

\subsection{Dynamics Supervision and Training Hyperparameters}
\label{app:hyperparams}

Within each segmented demonstration window, piecewise linear interpolation between adjacent discrete demonstration nodes constructs the continuous action curve $\gamma(t)$. During LIBERO simulation training, a random perturbation $\delta$ is applied to the translation and rotation components of the initial action with 50\% probability, at perturbation scales of 1 cm for translation and 0.03 rad for rotation; the gripper channel is represented via a continuous linear ramp without initial-action perturbation. The deviation decay rate is set to $k = -\ln(0.7)/0.05 \approx 7.13\ \text{s}^{-1}$, corresponding to an exponential decay factor of 0.7 per 50 ms control period, with reference time scale $\Delta t_0 = 0.05\ \text{s}$. During training, $Q=8$ query times are sampled independently and uniformly within the valid future time interval of each action window, optimizing solely the single weighted mean squared error loss $\mathcal{L}_{\mathrm{sol}}$ without auxiliary ODE residual terms or regularization penalties.

Across all three architectures, policies are trained jointly on the four LIBERO suites spanning 40 tasks with 50 demonstrations per task: the visuomotor policy is trained for 100 epochs and 1,051,200 optimizer updates with batch size 32 on a single NVIDIA A800 GPU with prediction horizon $H=8$ at 20 Hz; $\pi_{0.5}$ is fine-tuned for 3 epochs and 2,136 updates with global batch size 384 across multiple NVIDIA A800 GPUs with $H=8$ at 20 Hz; and ImageWAM is fine-tuned for 10 epochs and 23,150 updates with global batch size 120 on 8 NVIDIA A800 GPUs with $H=12$ at 20 Hz. On standard LIBERO, visuomotor policies are evaluated over 200 trials per suite across three random seeds, totaling 800 episodes per seed and 2,400 episodes overall, whereas $\pi_{0.5}$ and ImageWAM are evaluated over 100 and 250 trials per suite for 400 and 1,000 episodes in total, respectively. On LIBERO-Plus, visuomotor policies are evaluated across the six non-language perturbation categories over 1,200 episodes per seed, while $\pi_{0.5}$ and ImageWAM are evaluated across all seven perturbation categories including language instructions over 2,008 episodes.

\section{Execution Quality, Inference Latency, and Statistical Protocols}
\label{app:protocols}

\subsection{Hardware and Measurement Platforms}
\label{app:hardware}

All simulation training, closed-loop evaluation, and latency benchmarking are conducted on NVIDIA A800 GPUs at batch size 1, using FP32 precision for visuomotor policies and $\pi_{0.5}$ and BF16 precision for ImageWAM. Real-robot experiments are performed on an AgileX PiPER platform served by a single NVIDIA RTX 4090 GPU, with the controller dispatching joint commands at a nominal frequency of 15 Hz.

\subsection{Definitions of Physical Metrics and Inference Latency}
\label{app:metrics}

\begin{itemize}
\item \textbf{Measured End-Effector RMS Jerk}: Expressed in $\text{m/s}^3$, where lower values indicate smoother physical motion. In simulation, after discarding the initial 10 settling steps, world-frame end-effector positions $p_i$ are recorded directly after each control step at $\Delta t = 0.05\ \text{s}$. On the real robot, flange-center positions are computed via forward kinematics from measured left- and right-arm joint encoder angles and resampled to 15 Hz along physical timestamps. Jerk is computed via third-order forward differences $j_i = (p_{i+3} - 3p_{i+2} + 3p_{i+1} - p_i)/\Delta t^3$, and RMS jerk is the root mean square of $\|j_i\|_2$.
\item \textbf{Inter-Chunk Boundary Command Change}: Computed from the 6-DoF arm control commands actually dispatched and clipped to $[-1, 1]$, defined as the absolute difference between the first step of a newly planned action chunk and the last executed step of the preceding chunk, averaged across all 6 channels.
\item \textbf{P50 Inference Latency}: Expressed in milliseconds as the steady-state median latency after discarding the initial cold-start invocation. Simulation benchmarks report both action-head latency timed from cached observation features and full-policy latency encompassing visual encoding through action output; real-robot benchmarks report steady-state action-chunk planning latency on the RTX 4090 server.
\end{itemize}

\subsection{Random Seeds and Rounding Conventions}
\label{app:rounding}

Main visuomotor experiments---covering LIBERO, LIBERO-Plus, training compute cost, data efficiency, parameter efficiency, and simulation RMS jerk---train three independent random seeds (42, 0, and 1) and report the inter-seed mean and sample standard deviation. Ablation studies, three-level inductive-bias comparisons, mechanistic probes, and large pretrained model extensions follow a paired Seed-42 protocol. Throughout the paper, all means and percentage-point differences use standard half-up rounding, with relative gains computed from unrounded raw success counts prior to rounding.

\renewcommand{\thetable}{C\arabic{table}}
\setcounter{table}{0}

\section{Additional Simulation Results and Fine-Grained Breakdowns}
\label{app:sim}

\subsection{Per-Suite and Per-Perturbation Breakdowns on LIBERO and LIBERO-Plus}
\label{app:suites}

\begin{figure*}[!t]
\centering
\includegraphics[width=0.98\textwidth]{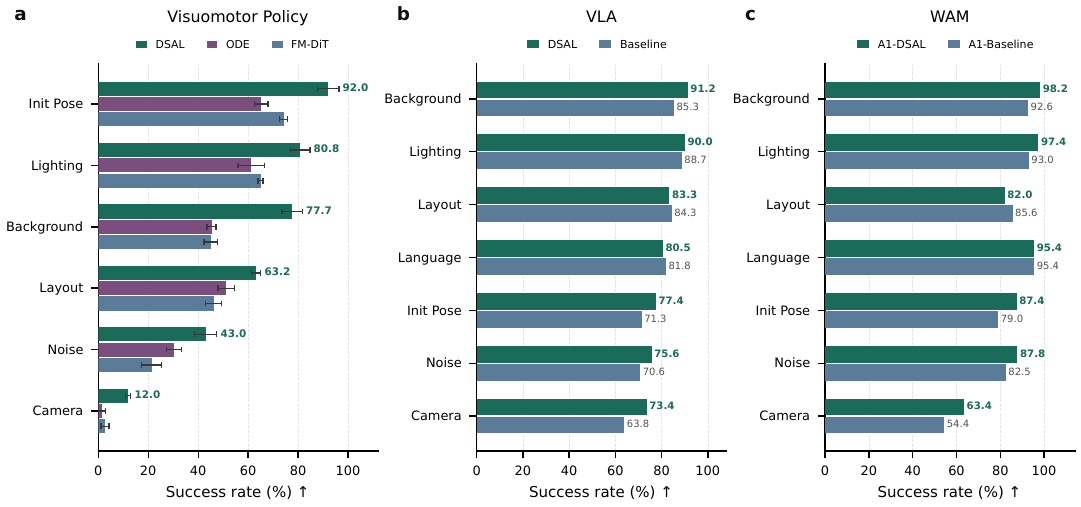}
\caption{Per-perturbation success rate breakdown on LIBERO-Plus. (a)~Three-seed mean and standard deviation of visuomotor policies across 6 non-language perturbation categories. (b)~VLA ($\pi_{0.5}$, epoch 3) comparison across all 7 perturbation categories. (c)~WAM (ImageWAM A1-Init Full, epoch 10) comparison across all 7 perturbation categories.}
\label{fig:app_plus}
\end{figure*}

To examine generalization across distinct task structures and environmental distribution shifts, Table~\ref{tab:app_suites} reports three-seed per-suite success rates for all eight visuomotor policies on LIBERO~\cite{liu2023libero} and LIBERO-Plus~\cite{fei2026liberoplus}, while Fig.~\ref{fig:app_plus} provides a fine-grained per-perturbation comparison across all three policy architectures on LIBERO-Plus. On visuomotor policies, DSAL outperforms both the explicit ODE and FM-DiT baselines across every one of the 6 environmental perturbation categories---leading explicit ODE by wide margins on robot initial-pose shifts (92.00\% vs.\ 65.17\%), background textures (77.67\% vs.\ 45.33\%), lighting changes (80.83\% vs.\ 61.17\%), and sensor noise (43.00\% vs.\ 30.33\%). On large-scale VLA and WAM architectures, DSAL likewise achieves substantial gains under the most challenging camera-viewpoint and robot initial-state perturbations.

\begin{table*}[!t]
\centering
\caption{Per-suite three-seed success rates of all eight visuomotor policies on LIBERO and LIBERO-Plus (\%, mean $\pm$ SD).}
\label{tab:app_suites}
\footnotesize
\setlength{\tabcolsep}{9pt}
\begin{tabular}{llrrrrr}
\toprule
Benchmark & Method & Spatial & Object & Goal & Long & Overall Mean \\
\midrule
LIBERO & \textbf{DSAL} & \textbf{98.17 $\pm$ 0.76} & \textbf{98.83 $\pm$ 1.15} & 96.33 $\pm$ 0.76 & \textbf{83.00 $\pm$ 4.00} & \textbf{94.08 $\pm$ 1.04} \\
LIBERO & ODE Policy & 95.33 $\pm$ 1.26 & 98.17 $\pm$ 0.58 & \textbf{96.83 $\pm$ 1.15} & \textbf{83.00 $\pm$ 2.78} & 93.33 $\pm$ 1.05 \\
LIBERO & FM-DiT & 85.83 $\pm$ 0.76 & 95.67 $\pm$ 1.53 & 89.17 $\pm$ 2.75 & \textbf{83.00 $\pm$ 1.73} & 88.42 $\pm$ 1.13 \\
LIBERO & A2A-DiT & 82.83 $\pm$ 1.76 & 95.83 $\pm$ 0.29 & 90.00 $\pm$ 2.18 & 78.50 $\pm$ 2.18 & 86.79 $\pm$ 0.69 \\
LIBERO & FM-UNet & 83.50 $\pm$ 4.58 & 97.00 $\pm$ 1.32 & 88.67 $\pm$ 4.01 & 78.00 $\pm$ 0.87 & 86.79 $\pm$ 1.35 \\
LIBERO & DDPM-UNet & 83.83 $\pm$ 4.07 & 95.17 $\pm$ 1.04 & 89.17 $\pm$ 2.47 & 78.67 $\pm$ 0.58 & 86.71 $\pm$ 1.09 \\
LIBERO & DDPM-DiT & 82.83 $\pm$ 2.75 & 94.17 $\pm$ 0.29 & 90.67 $\pm$ 5.01 & 77.83 $\pm$ 1.76 & 86.38 $\pm$ 1.15 \\
LIBERO & ACT & 73.17 $\pm$ 1.26 & 91.83 $\pm$ 1.26 & 73.83 $\pm$ 6.79 & 75.67 $\pm$ 3.79 & 78.63 $\pm$ 2.01 \\
\midrule
LIBERO-Plus & \textbf{DSAL} & \textbf{64.78 $\pm$ 0.84} & \textbf{69.67 $\pm$ 0.58} & \textbf{65.00 $\pm$ 2.65} & \textbf{46.33 $\pm$ 1.67} & \textbf{61.44 $\pm$ 1.00} \\
LIBERO-Plus & ODE Policy & 49.56 $\pm$ 2.17 & 42.00 $\pm$ 4.51 & 44.67 $\pm$ 0.88 & 33.56 $\pm$ 0.51 & 42.44 $\pm$ 1.21 \\
LIBERO-Plus & FM-DiT & 46.11 $\pm$ 2.83 & 49.33 $\pm$ 2.03 & 40.78 $\pm$ 1.64 & 33.33 $\pm$ 1.00 & 42.39 $\pm$ 1.07 \\
LIBERO-Plus & A2A-DiT & 42.78 $\pm$ 0.69 & 47.44 $\pm$ 2.34 & 38.44 $\pm$ 2.12 & 30.89 $\pm$ 2.22 & 39.89 $\pm$ 0.51 \\
LIBERO-Plus & FM-UNet & 44.67 $\pm$ 2.31 & 43.22 $\pm$ 3.56 & 34.67 $\pm$ 0.88 & 31.89 $\pm$ 2.14 & 38.61 $\pm$ 1.13 \\
LIBERO-Plus & DDPM-UNet & 36.44 $\pm$ 3.95 & 32.22 $\pm$ 5.35 & 27.44 $\pm$ 3.20 & 27.33 $\pm$ 2.08 & 30.86 $\pm$ 0.87 \\
LIBERO-Plus & DDPM-DiT & 47.22 $\pm$ 3.60 & 50.56 $\pm$ 2.87 & 40.33 $\pm$ 2.52 & 32.89 $\pm$ 1.58 & 42.75 $\pm$ 1.54 \\
LIBERO-Plus & ACT & 34.33 $\pm$ 3.18 & 39.33 $\pm$ 2.03 & 28.78 $\pm$ 0.84 & 31.44 $\pm$ 1.02 & 33.47 $\pm$ 1.24 \\
\bottomrule
\end{tabular}
\end{table*}

\subsection{Complete Comparison Against External Prefix-Constraint Methods on \texorpdfstring{$\pi_{0.5}$}{pi0.5}}
\label{app:rtc}

\begin{table*}[!t]
\centering
\caption{Complete comparison against external prefix-constraint methods on $\pi_{0.5}$ VLA on LIBERO (epoch 3, 400 episodes).}
\label{tab:app_rtc}
\footnotesize
\setlength{\tabcolsep}{4.4pt}
\begin{tabular}{llccrrrrrrr}
\toprule
Configuration & Execution Mode & Stride $s$ & Delay $d$ & Spatial & Object & Goal & Long & Overall Success (\%) & RMS Jerk (m/s$^3$) & Boundary Change \\
\midrule
\textbf{DSAL} & Native sync & 8 & --- & 97.0 & 99.0 & 98.0 & 89.0 & 95.75 & 4.691 & 0.02041 \\
Baseline & Native sync & 8 & --- & 98.0 & 98.0 & 95.0 & 88.0 & 94.75 & 7.117 & 0.06285 \\
+Guided RTC & Async guided & 4 & 0 & 98.0 & 99.0 & 96.0 & 85.0 & 94.50 & 6.611 & 0.04240 \\
+Guided RTC & Async guided & 4 & 1 & 97.0 & 100.0 & 96.0 & 88.0 & 95.25 & 6.230 & 0.03768 \\
+Guided RTC & Async guided & 4 & 2 & 97.0 & 100.0 & 99.0 & 94.0 & \textbf{97.50} & 6.168 & 0.03645 \\
+Trained RTC & Async prefix & 4 & 0 & 93.0 & 98.0 & 96.0 & 88.0 & 93.75 & 8.917 & 0.07093 \\
+Trained RTC & Async prefix & 4 & 1 & 95.0 & 96.0 & 87.0 & 85.0 & 90.75 & 5.262 & \textbf{0.01857} \\
+Trained RTC & Async prefix & 4 & 2 & 95.0 & 95.0 & 83.0 & 91.0 & 91.00 & \textbf{4.642} & 0.01899 \\
\bottomrule
\end{tabular}
\end{table*}

At the 20 Hz simulation control rate, each control step spans $\Delta t = 50\ \text{ms}$. Because inference latency in conventional high-latency iterative flow-matching models substantially exceeds a single control period, RTC~\cite{black2025rtc} and Training-Time RTC~\cite{black2025trainingtimertc} adopt an asynchronous execution scheme: observations are refreshed and the next action chunk is requested every 4 executed steps---twice the observation and replanning frequency of native synchronous execution---while the controller continues executing $d$ committed steps from the previous chunk during inference and enforces those $d$ committed actions as a prefix constraint to stitch adjacent chunks. On an NVIDIA A800, full-policy P50 planning latency reaches 106.49 ms for inference-time prefix-guided Guided RTC, corresponding to a physical delay of $d=2$ control steps, and 65.99 ms for training-time prefix-conditioned Trained RTC, exceeding a single 50 ms control period and likewise requiring the $d=2$ delay setting. Native DSAL, by contrast, requires only 41.83 ms---well within a single 50 ms control step---satisfying real-time control directly under native synchronous replanning every 8 steps with zero asynchronous scheduling and zero prefix constraints. To provide a complete picture across delay settings, we evaluate both asynchronous prefix-constraint methods across the full $d \in \{0, 1, 2\}$ spectrum against native synchronous policies (Table~\ref{tab:app_rtc}).

Results show that Trained RTC conditions solely on a hard prefix of $d$ steps; consequently, at $d=0$ its prefix constraint vanishes, causing end-effector RMS jerk and inter-chunk boundary command change to degrade to 8.917 m/s$^3$ and 0.07093, respectively, whereas at $d=1, 2$ its prefix smoothing takes effect at the expense of overall success rate dropping to 90.75\%--91.00\%. Guided RTC leverages soft masking and inference-time gradient guidance to reach 97.50\% success at $d=2$, yet incurs a 2.55$\times$ inference latency overhead while still exhibiting noticeably worse end-effector RMS jerk and boundary command change than native DSAL. Native synchronous DSAL thus achieves the strongest overall balance across task accuracy, real-time responsiveness, and motion smoothness without elevated replanning frequency or external prefix constraints.

\renewcommand{\thetable}{D\arabic{table}}
\setcounter{table}{0}

\section{Real-Robot Task Details, Multi-Frame Rollouts, and Specialized Evaluations}
\label{app:realworld}

\subsection{Task Procedures and Multi-Frame Execution Sequences}
\label{app:tasks}

\begin{figure*}[!t]
\centering
\includegraphics[width=0.98\textwidth]{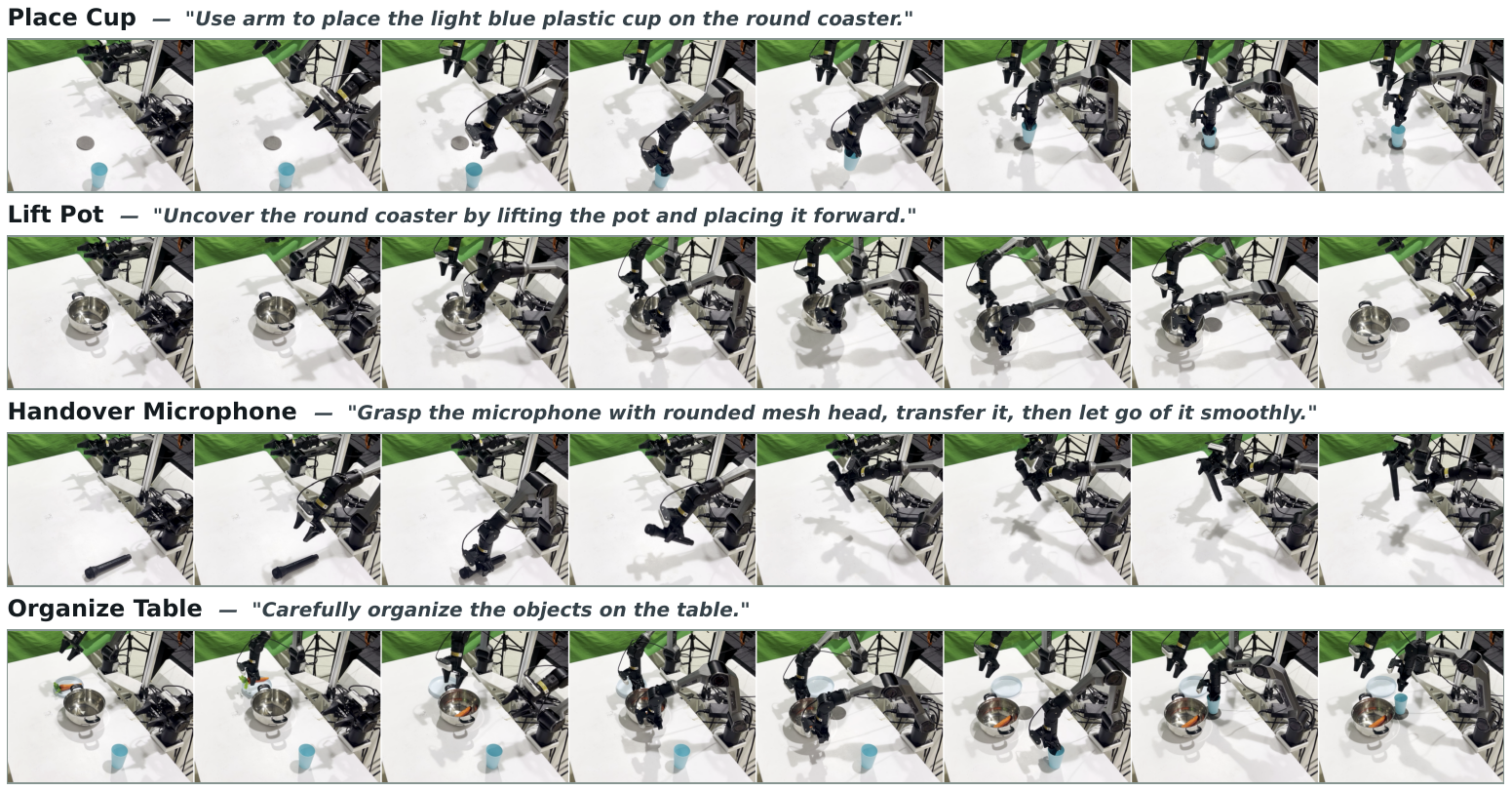}
\caption{Complete multi-frame real-robot execution sequences across all four tasks. Organized as a 4-row $\times$ 8-frame equidistant continuous keyframe filmstrip under a unified tabletop camera crop with task names and language instructions annotated above each row, illustrating full physical rollouts of DSAL executing Place Cup, Lift Pot, Handover Microphone, and the three-stage long-horizon Organize Table task on the AgileX PiPER platform.}
\label{fig:app_sequences}
\end{figure*}

Real-robot experiments are performed on an AgileX PiPER platform across four representative tasks evaluated under binary full-task completion criteria, with three-stage fine-grained progress additionally recorded on the long-horizon Organize Table task. Standard evaluations test each method for 20 trials per task under continuous randomization of target object positions, tabletop backgrounds, ambient lighting, and initial configurations; complete multi-frame physical execution rollouts for all four tasks are presented in Fig.~\ref{fig:app_sequences}:
\begin{enumerate}
\item \textbf{Place Cup}: A single arm grasps a cup from the tabletop and aligns it precisely onto the center of a target coaster;
\item \textbf{Lift Pot}: Both arms approach narrow side handles in coordination and lift the pot steadily;
\item \textbf{Handover Microphone}: One arm grasps a microphone and brings it to the central workspace, where the other arm dynamically takes over to complete the handover;
\item \textbf{Organize Table}: A three-stage long-horizon sequential task requiring the robot to place a target object into a pot, move the pot in dual-arm coordination to uncover the coaster beneath, and accurately place a cup onto the coaster.
\end{enumerate}

\subsection{Three-Stage Completion Rates and Stage Scores on Long-Horizon Organize Table}
\label{app:stages}

\begin{table*}[!t]
\centering
\caption{Three-stage completion rates and mean stage scores on standard Organize Table (\%).}
\label{tab:app_stages}
\footnotesize
\setlength{\tabcolsep}{4.0pt}
\begin{tabular}{llrrrr}
\toprule
Architecture & Method & Stage 1: Object in Pot & Stage 2: Move Pot Off Coaster & Stage 3: Place Cup (Full Success) & Mean Stage Score \\
\midrule
Visuomotor Policy & Baseline & 65.0 & 35.0 & 15.0 & 38.3 \\
Visuomotor Policy & ODE Policy & 75.0 & 50.0 & 25.0 & 50.0 \\
Visuomotor Policy & \textbf{DSAL} & \textbf{90.0} & \textbf{70.0} & \textbf{45.0} & \textbf{68.3} \\
\midrule
VLA ($\pi_{0.5}$) & Baseline & \textbf{90.0} & 70.0 & 45.0 & 68.3 \\
VLA ($\pi_{0.5}$) & +Guided RTC & 80.0 & 50.0 & 25.0 & 51.7 \\
VLA ($\pi_{0.5}$) & +Trained RTC & 85.0 & 60.0 & 35.0 & 60.0 \\
VLA ($\pi_{0.5}$) & \textbf{DSAL} & \textbf{90.0} & \textbf{75.0} & \textbf{50.0} & \textbf{71.7} \\
\midrule
WAM (ImageWAM) & Baseline & 75.0 & 35.0 & 15.0 & 41.7 \\
WAM (ImageWAM) & \textbf{DSAL} & \textbf{90.0} & \textbf{70.0} & \textbf{45.0} & \textbf{68.3} \\
\bottomrule
\end{tabular}
\end{table*}

Table~\ref{tab:app_stages} details per-stage completion rates and mean stage scores across all three policy architectures on Organize Table, where completing 0, 1, 2, or 3 stages in a trial receives a score of 0, 1/3, 2/3, or 1, respectively, expressed as a percentage. On the visuomotor policy and WAM architectures, DSAL improves mean stage score by 30.0 and 26.7 percentage points, respectively; on VLA, DSAL likewise achieves the highest overall stage score of 71.7\%, demonstrating the compounding advantage of continuous dynamics supervision over multi-stage long-horizon execution.

\subsection{Real-Robot Out-of-Distribution Evaluation Suite and Scene Gallery}
\label{app:ood}

\begin{figure*}[!t]
\centering
\includegraphics[width=0.96\textwidth]{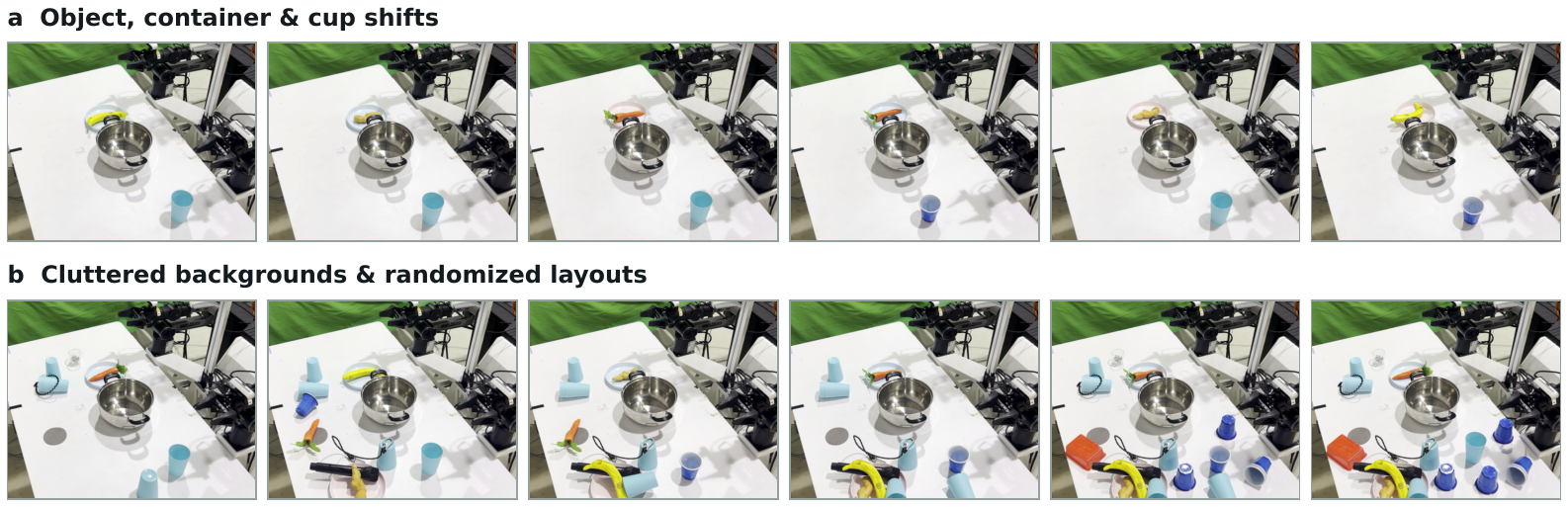}
\caption{Gallery of real-robot out-of-distribution and randomized-layout evaluation scenes. Displayed as a wide 2 $\times$ 6 scene grid illustrating demanding physical evaluation conditions: (a)~out-of-distribution object, container, and cup replacements (6 representative scenes); (b)~cluttered background distractors and randomized object positions and orientations (6 representative scenes).}
\label{fig:app_ood}
\end{figure*}

For the VLA model $\pi_{0.5}$, we further design an out-of-distribution generalization suite on the long-horizon Organize Table task spanning 10 object and scene variations---including novel object instances within seen categories, unseen object categories, altered container and cup appearances or geometries, multi-factor compound shifts, and cluttered background layouts---evaluated for 5 trials per setting per model, totaling 50 episodes per model and 100 episodes across the two models, with representative evaluation scenes shown in Fig.~\ref{fig:app_ood}. Evaluation results show that DSAL consistently sustains execution performance on par with the pretrained baseline model across these unseen objects, container geometries, and cluttered tabletop environments, demonstrating that switching action supervision to DSAL fully preserves the zero-shot generalization capability of large pretrained models while substantially improving inference efficiency and motion quality.

\renewcommand{\thetable}{E\arabic{table}}
\setcounter{table}{0}

\section{Complete Quantitative Results of Dynamical Mechanistic Analysis}
\label{app:mechanism}

\begin{table*}[!t]
\centering
\caption{Directional deviation retention rates under six-axis translation (20 mm) and rotation (0.06 rad) offsets (\%).}
\label{tab:app_retention}
\footnotesize
\setlength{\tabcolsep}{10pt}
\begin{tabular}{lrrrrr}
\toprule
Perturbation Component \& Time & Analytic Theory & \textbf{DSAL} & ODE Policy & w/o Perturb. & w/o Decay \\
\midrule
Translation $\cdot$ 200 ms & 24.01 & \textbf{24.04} & 28.27 & 101.30 & 100.36 \\
Translation $\cdot$ 400 ms & 5.76 & \textbf{5.02} & 10.13 & 100.15 & 99.99 \\
Rotation $\cdot$ 200 ms & 24.01 & \textbf{23.76} & 26.45 & 104.82 & 100.36 \\
Rotation $\cdot$ 400 ms & 5.76 & \textbf{4.68} & 9.00 & 107.55 & 100.09 \\
\bottomrule
\end{tabular}
\end{table*}

\subsection{Probe Design and Quantitative Metrics}
\label{app:probe}

Section~\ref{sec:ablation} demonstrated through logarithmic error curves and 32-direction polar profiles that DSAL closely matches the theoretical distribution prescribed by the analytic solution. Here we provide the complete mathematical formulation of this mechanistic probe along with quantitative breakdowns across degrees of freedom and temporal segments. Specifically, we extract 169 overlapping sliding windows from a held-out expert demonstration in LIBERO-Long; holding all visual observations, language instructions, and robot states strictly fixed, we apply a known 3D offset $\delta$ solely to the initial action and record the difference between perturbed and clean predictions, $\Delta a(\tau) = \hat{a}_{\mathrm{pert}}(\tau) - \hat{a}_{\mathrm{clean}}(\tau)$. By Eq.~\eqref{eq:analytic} in the main text, the theoretical analytic solution stipulates that this displacement contracts isotropically and exponentially along the initial offset direction, $\Delta a^*(\tau) = g(\tau)\delta$, where $g(\tau) = e^{-k\tau} = 0.7^{\tau / 0.05\text{ s}}$.

To simultaneously test whether predicted trajectories faithfully reproduce this analytic distribution in both spatial direction and decay magnitude, we employ two complementary metrics:
\begin{enumerate}
\item \textbf{3D Deviation RMSE}: Measures the root-mean-square Euclidean distance in millimeters between predicted 3D displacement vectors and theoretical analytic displacement vectors, increasing whenever predictions deviate in either magnitude or spatial direction:
{\small
\begin{equation*}
\mathrm{RMSE}_{\mathrm{3D}} = \sqrt{\frac{1}{N_w D H}\sum_{w,d,j}\bigl\|\Delta a_{w,d}(\tau_j) - g(\tau_j)\delta_d\bigr\|_2^2},
\end{equation*}}%
where $N_w = 169$ is the number of sliding windows, $D$ is the number of perturbation directions, and $H = 8$ is the number of query steps.
\item \textbf{Directional Deviation Retention Rate}: Projects the predicted displacement onto the unit initial-offset direction $\hat{u}_d = \delta_d / \|\delta_d\|_2$ and reports the percentage of the initial offset retained at query time $\tau$, directly reflecting the temporal convergence rate:
\begin{equation*}
\rho(\tau) = \frac{\langle \Delta a(\tau), \hat{u}_d \rangle}{\|\delta_d\|_2} \times 100\%.
\end{equation*}
\end{enumerate}

\subsection{Complete Quantitative Results Across Translation and Rotation Degrees of Freedom}
\label{app:dof}

Applying 20 mm translation offsets and 0.06 rad rotation offsets separately along the six signed world coordinate axes, we examine convergence at two representative physical instants, 200 ms and 400 ms (Table~\ref{tab:app_retention}). Under the theoretical analytic solution, 24.01\% and 5.76\% of the initial offset are retained at 200 ms and 400 ms, respectively. Empirical measurements show that DSAL closely matches the theoretical curve across both translation and rotation degrees of freedom---attaining 24.04\% on translation at 200 ms, within 0.03 percentage points of theory---whereas the explicit ODE baseline exhibits a pronounced lagging bias, and the two ablation variants lacking initial-action perturbation or exponential decay remain near 100\% across the entire window, failing to capture the continuous convergence dynamics prescribed by the analytic solution.

\begin{table*}[!t]
\centering
\caption{3D deviation RMSE across three representative demonstration windows (32-direction transverse ring, mm).}
\label{tab:app_windows}
\footnotesize
\setlength{\tabcolsep}{10pt}
\begin{tabular}{llrrrr}
\toprule
Window & Demonstration Interval & \textbf{DSAL} & ODE Policy & w/o Perturb. & w/o Decay \\
\midrule
W1 & 2.15--2.55 s & \textbf{0.356} & 2.297 & 14.292 & 14.958 \\
W2 & 4.75--5.15 s & \textbf{0.446} & 1.749 & 16.343 & 15.197 \\
W3 & 8.05--8.45 s & \textbf{0.943} & 1.918 & 14.284 & 14.939 \\
\midrule
\textbf{Full Demo 169 Windows (World XY Ring)} & \textbf{Full trajectory} & \textbf{0.481} & 2.225 & 15.405 & 15.125 \\
\bottomrule
\end{tabular}
\end{table*}

\subsection{Cross-Segment 3D Deviation Error Analysis Across Representative Windows}
\label{app:windows}

To verify that the learned dynamical distribution holds throughout an entire demonstration rather than within a single movement phase, we partition the held-out demonstration evenly into early, middle, and late thirds, selecting representative motion windows W1 (2.15--2.55~s), W2 (4.75--5.15~s), and W3 (8.05--8.45~s), and sample 32 equispaced initial-action starting points along a 20 mm circle in the transverse plane perpendicular to each window's net expert displacement. As reported in Table~\ref{tab:app_windows}, DSAL maintains sub-millimeter 3D deviation RMSE across all three temporal segments---ranging from 0.356 to 0.943 mm---which is approximately 2$\times$ to 6$\times$ smaller than the 1.749--2.297 mm of explicit ODE, 4.6$\times$ smaller on average across the full demonstration, and over an order of magnitude smaller than both ablation variants. This cross-segment quantitative evidence confirms that the policy consistently internalizes the continuous dynamical law prescribed by the analytic solution across the full temporal span of demonstrations and all spatial directions.

\end{document}